\documentclass[10pt,twocolumn,letterpaper]{article}

\usepackage[pagenumbers]{cvpr} 
\usepackage{multirow}
\definecolor{cvprblue}{rgb}{0.21,0.49,0.74}
\usepackage[pagebackref,breaklinks,colorlinks,allcolors=cvprblue]{hyperref}
\usepackage{microtype}
\def\confName{CVPR}
\def\confYear{2027}
\newcommand{\tworow}[2]{\begin{tabular}[c]{@{}c@{}}#1\vspace{-2pt}\\#2\end{tabular}}

\title{ReScene: Editable Cinematic Transfer from a Reference Scene}

\author{Seunghyun Shin$^{1}$ \quad Sangeyl Lee$^{2}$ \quad Seungho Park$^{2}$ \quad Wooseok Jeon$^{2}$ \quad Hae-Gon Jeon$^{2, \dagger}$\\
$^{1}$GIST\quad $^{2}$Yonsei University\\[-0.2em]
{\small\href{https://seunghyuns98.github.io/ReScene}{\texttt{https://seunghyuns98.github.io/ReScene}}}}
\begin{document}
\twocolumn[{%
\maketitle
\begin{center}
    \centering
    \captionsetup{type=figure}
    \vspace{-9.5mm}
    \includegraphics[width=\textwidth]{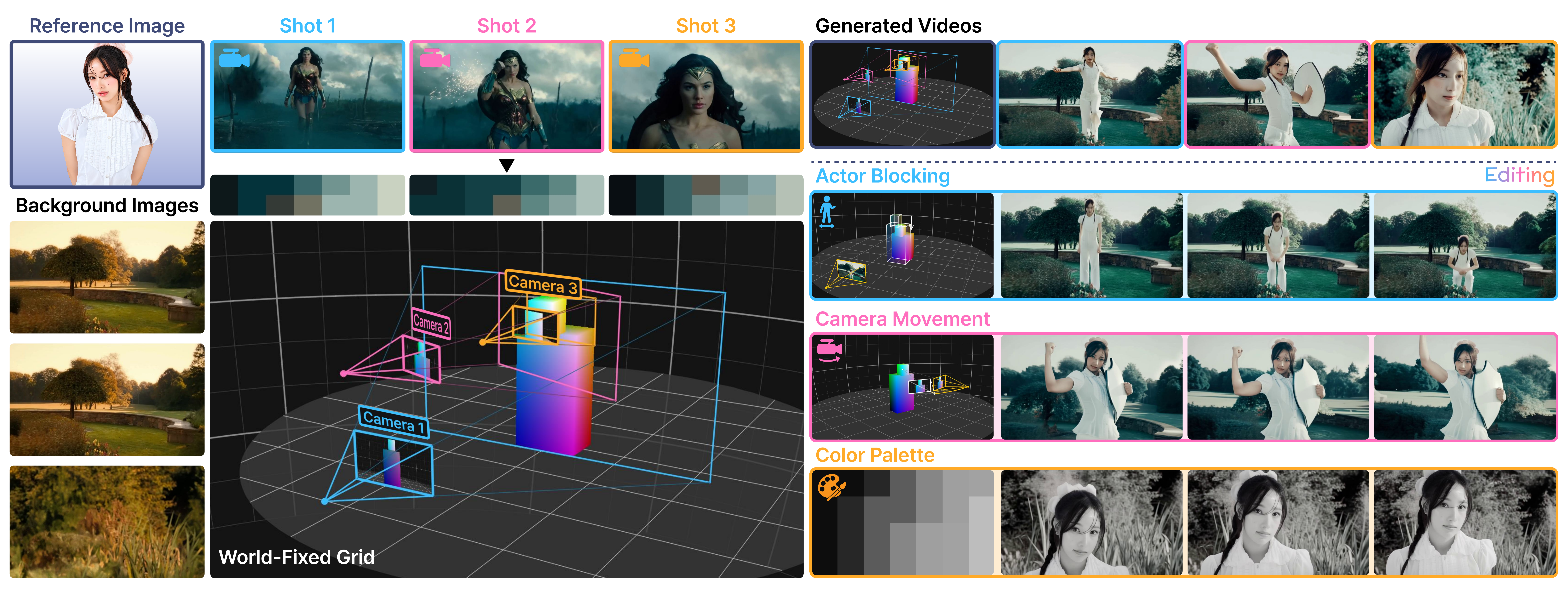}
    \vspace{-7.5mm}
    \captionof{figure}{\textbf{Editable cinematic transfer.} ReScene transfers cinematic direction to new actors and backgrounds using a factorized representation extracted from a reference scene. The representation supports selective editing of actor blocking, camera motion, and color palettes.}
    \vspace{-1mm}
    \label{fig:teaser}
\end{center}%
}]

\maketitle
\begin{abstract}
\vspace{-9mm}

Cinematic direction is shaped by how visual elements such as actor blocking, camera movement, and color palettes work together to present a scene.
In this paper, we formulate cinematic transfer as reusing directing choices to generate scenes with new actors and backgrounds.
To this end, we present ReScene, a framework that jointly generates multiple shots using a factorized directing representation extracted from a reference scene.
This representation comprises coarse, oriented 3D head and body volumes for each actor, camera trajectories, and shot-level color palettes.
To guide generation, we encode actor geometry and camera trajectories in a single guidance video by rendering the volumes against a world-fixed grid, providing distinct actor and camera motion cues.
The palettes are converted into color reference images for each shot.
The generator combines these visual conditions with target actor and background references to synthesize a new scene.
We apply masked attention based on the projected actor volumes to associate each actor reference with its intended regions across shots. 
The representation also allows users to edit individual directing factors while keeping the other input conditions fixed.
Extensive experiments, including user studies, demonstrate the effectiveness of ReScene in transferring cinematic direction while maintaining intended actor assignments across shots and supporting selective editing of directing factors.

\end{abstract}  
\vspace{-6mm}

\section{Introduction}
\label{sec:intro}
Cinematic storytelling relies on deliberate visual choices that guide attention and influence the audience's understanding of a scene~\cite{bordwell2005figures}.
Actor blocking, camera movement, and color palette offer different means of presenting the story and conveying mood and emotion~\cite{block2020visual}.
For example, in the hillside dance scene of \textit{La La Land}, a man and a woman are shown from head to toe so viewers can follow their dance movements.
The camera follows them in a continuous take to draw viewers into the scene, while the twilight colors contribute to the film's romantic atmosphere~\cite{schwartz2016lalaland}.
A creator may draw on these directing choices when planning a new scene with different actors and surroundings.

Recent advances in video generation models~\cite{wan2025wan, blattmann2023stable, hacohen2024ltx} open up new possibilities for applying cinematic techniques from existing films to new visual stories.
Existing methods provide ways to reuse character motion~\cite{hu2024animate, jiang2025vace, hu2025animate, zhang2024mimicmotion, lee2026welike2party}, camera movement~\cite{luo2025camclonemaster, shin2026trimotion}, or color style~\cite{shin2025video, he2026colorfm} from reference footage.
We aim to bring these capabilities together, transferring key aspects of the reference scene, including actor blocking, camera movement, and color palette, to new actors and settings.
We refer to this task as \textit{cinematic transfer}.
However, cinematic transfer poses challenges for both generation frameworks and guidance representations.

First, current frameworks offer limited support for jointly transferring these directing factors in a single generation process.
A possible alternative is to combine specialized models in sequence.
Each stage must then achieve its own objective while preserving target content and the edits made in earlier stages.
This coordination is challenging for actor and camera control, as both affect an actor's projected position, scale, and visibility.

Second, existing guidance representations are not well suited to cinematic transfer, which requires preserving actor blocking while allowing changes to actors and backgrounds.
Depth maps encode source body shapes and background geometry, whereas pose sequences specify detailed body motion.
These representations can restrict adaptation to new content.
Coarse 2D boxes offer greater flexibility but do not explicitly encode actor depth or torso orientation.

To address these challenges, we propose ReScene, a framework that brings the selected directing factors into a shared generation process.
Our key idea is to extract coarse actor geometry, camera trajectories, and color palettes for each shot as separate controls and use them together to guide generation.
These controls retain the source scene's spatial and color cues while leaving detailed appearance and performance open to change.
Such separation also supports selective editing, allowing users to revise individual factors before generation while keeping the remaining control parameters fixed~(\cref{fig:teaser}).

For actor geometry, we account for the varied framing of film shots, where only an actor's face or upper body may be visible.
Each actor is thus represented by separate, oriented head and body volumes that capture placement, depth, and torso orientation.
Also, we assign coordinate-based colors to the volume surfaces to provide orientation cues after projection.
Within each shot, we project these volumes and a world-fixed grid onto the image plane using the extracted camera trajectory to form a guidance video.
The grid provides a camera-motion cue decoupled from actor motion, as its projection changes with camera movement but remains fixed when only the actors move.

For generation, each shot's guidance video, palette image, background reference, and action description are combined with the target actor references.
The generator synthesizes all shots jointly while preserving the duration of each source shot.
Masked attention routes each actor reference to its projected regions across shots, while background references, palettes, and action descriptions are assigned to their corresponding shots.

Quantitative and qualitative evaluations demonstrate the effectiveness of ReScene in transferring cinematic direction to new actors and backgrounds.
User studies further support these findings through assessments of transfer fidelity, perceptual quality, edit adherence, and content preservation, capturing aspects of the results that are not fully reflected in computational metrics.
Finally, selective editing experiments show that ReScene can modify a selected directing factor while preserving other aspects of the scene.

\section{Related Work}
\label{sec:related}

\noindent \textbf{Cinematic Video Generation.}
Cinematic video generation aims to turn directing intent through staging, framing, and shot organization.
Language-driven planners generate camera trajectories or structured motion plans from descriptions and scene context~\cite{courant2024exceptional,zhang2025gendop,kizil2026lamp}.
Actor-aware approaches further relate camera framing to subject motion~\cite{courant2026pulp,kizil2026auteur}.
For example, Auteur~\cite{kizil2026auteur} expresses shot size, viewing angle, and composition relative to the actor.
Realizing shot plans in generated video also involves controlling subject and camera motion~\cite{yang2024direct,wang2024motionctrl,feng2025i2vcontrol,el2026actcam} and specifying spatial composition through scene-space controls or 3D layouts~\cite{xing2025motioncanvas,wang2025cinemaster,bhat2026loosecontrolvideo,zou2026mise}.

Beyond individual shots, methods introduce shot boundaries and shot-specific conditioning for joint generation~\cite{kara2025shotadapter,wu2026cinetrans,meng2026holocine} or coordinate camera plans and cinematic transitions across shots~\cite{yang2026shotverse,wu2026shotdirector}.
FilMaster~\cite{huang2025filmaster} further uses retrieved film examples to guide camera language and audiovisual editing to shape cinematic rhythm.

\vspace{1.5mm}
\noindent \textbf{Reference-Based Video Generation}
Reference images provide visual details that are difficult to specify precisely through text.
Subject-driven methods combine image and text conditions to customize appearance~\cite{jiang2024videobooth,liu2025phantom}.
Video Alchemist~\cite{chen2025multi} extends this setting to multiple foreground subjects and background references.

Appearance conditioning can also be combined with spatial and motion constraints.
VACE~\cite{jiang2025vace} integrates reference images and video guidance through a shared conditioning interface.
DreamVideo-2 and DreamVideo-Omni associate subject references with spatial and motion conditions, allowing appearance and movement to be specified together~\cite{wei2024dreamvideo, wei2026dreamvideo}.
MultiShotMaster~\cite{wang2026multishotmaster} combines subject and background references with spatial grounding and configurable shot durations for joint multi-shot generation.

Reference videos provide motion examples that can be transferred to new content.
WeLike2Party~\cite{lee2026welike2party} transfers motion from a driving video to multiple subjects in a reference image.
Camera control methods~\cite{luo2025camclonemaster,shin2026trimotion} support camera motion transfer from reference footage, while OmniDirector~\cite{liu2026omnidirector} supports multi-shot camera cloning through a visual grid representation.

\vspace{1.5mm}
\noindent \textbf{ReScene's Approach.} 
Planning-based approaches provide tools for specifying shots, but planning alone does not fully reflect the directing choices of an existing scene.
Reference-based generation enables appearance customization and motion transfer, yet cinematic transfer additionally requires distinguishing the source cues to retain from the actors and locations to replace.
ReScene addresses these requirements by extracting actor blocking, camera motion and color palettes into an explicit directing representation.
We combine this representation with spatially routed actor references and shot-specific background images for joint generation.

\begin{figure*}[t]
  \centering
   \includegraphics[width=1\linewidth]{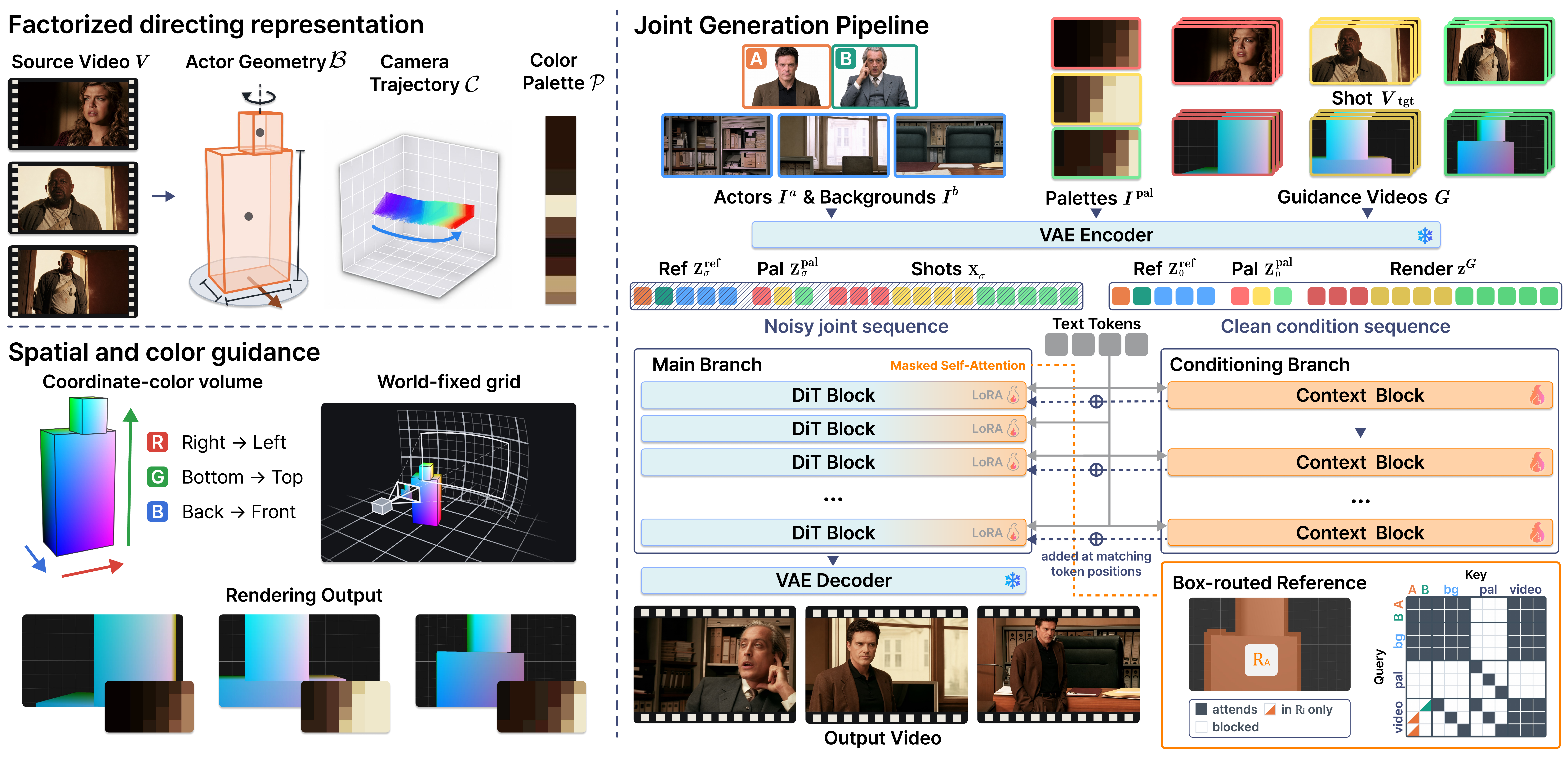}
   \vspace{-6mm}
    \caption{\textbf{Overall Pipeline of Rescene.} We convert source actor geometry, camera trajectories, and color palettes into visual conditions for joint multi-shot generation. Masked attention routes each actor reference to its projected regions.}
    \vspace{-6mm}
   \label{fig:pipeline}
\end{figure*}

\section{Method}
\label{sec:method}

Given a source scene, target actor reference images, shot-specific background reference images, and text descriptions, our goal is to generate a new scene that preserves the source scene's actor blocking, camera movement, and color palettes while featuring the specified actors, backgrounds, and actions.
The overall pipeline is illustrated in \cref{fig:pipeline}.


\subsection{Factorized Directing Representation}
\label{sec:repr}
Let $V=\{V_s\}_{s=1}^{S}$ denote the source scene, where shot $s$ contains $F_s$ frames.
We represent its cinematic direction as
\begin{equation}
\mathcal{D}=\bigl\{(F_s,\mathcal{B}_s,\mathcal{C}_s,\mathcal{P}_s)\bigr\}_{s=1}^{S},
\label{eq:directing-representation}
\end{equation}
where $\mathcal B_s$ describes actor geometry over time, $\mathcal C_s$ contains the camera parameters, and $\mathcal P_s$ specifies the color palette for shot $s$.
We omit the shot index when describing quantities within a single shot.

\vspace{1.5mm}
\noindent \textbf{Actor geometry.}
We describe actor blocking with coarse 3D volumes that encode position, spatial extent, and torso orientation, while leaving detailed body shape and gestures to the generator.
A single full-body cuboid assigns the same width and depth to the head and body, which can produce overly broad coverage around the head in close-up shots.
We therefore represent each actor with separate, oriented body and head volumes to provide part-specific spatial guidance across shot scales.
For actor $i$ at frame $t$, its geometry is defined as
\begin{equation}
\begin{aligned}
B_{i,t}&=\{B^{\mathrm{body}}_{i,t},B^{\mathrm{head}}_{i,t}\},\\
B^{k}_{i,t}&=(\mathbf{p}^{k}_{i,t},\theta_{i,t},\mathbf{e}^{k}_{i,t}),
\quad k\in\{\mathrm{body},\mathrm{head}\},
\end{aligned}
\label{eq:actor-geometry}
\end{equation}
where $\mathbf p^k_{i,t}$ is the part center and $\mathbf e^k_{i,t}$ contains its width, height, and depth.
We use the first frame's camera coordinate system for each shot, with the cuboids upright along its vertical axis.
The yaw $\theta_{i,t}$ specifies torso orientation about this axis and is shared by both parts.
For shot $s$, $\mathcal B_s$ contains $B_{i,t}$ for all actors $i$ and frames $t\in \{0,\ldots,F_s-1\}$.

\vspace{1.5mm}
\noindent \textbf{Camera trajectory and color palette.}
The camera trajectory is $\mathcal{C}_s=\{(\mathbf{K}_t,\mathbf{R}_t,\mathbf{t}_t)\}_{t=0}^{F_s-1}$, where $\mathbf{K}_t$ denotes the intrinsic matrix and $(\mathbf{R}_t,\mathbf{t}_t)$ specifies the world-to-camera pose.
The estimated geometry and camera translation are defined up to relative scale.
For color, we apply CIELAB $k$-means with eight clusters to shot pixels.
The resulting color palette $\mathcal{P}_s=\{(\mathbf{c}_j,w_j)\}_{j=1}^{8}$ stores each cluster center and its pixel proportion.

\vspace{1.5mm}
\noindent \textbf{Representation extraction.}
Within each shot, SAM~3.1~\cite{carion2026sam} provides person masks and tracks, and VGGT-$\Omega$~\cite{wang2026vggt} estimates camera parameters and depth.
SAM~3D Body~\cite{yang2026sam} estimates body geometry using the person detections and estimated intrinsics.
These estimates are used to construct the two-part volumes in the shot frame.
We assign shared actor indices to tracks matched across shots using face embeddings~\cite{deng2019arcface} and pairwise verification by a vision-language model~\cite{bai2025qwen3}.
Further extraction and matching details are provided in the supplementary material.

\subsection{Spatial and Color Guidance}
\label{sec:guidance}
We convert the extracted representation into visual conditions for generation.
For each shot, actor geometry $\mathcal{B}_s$ and camera trajectory $\mathcal{C}_s$ jointly determine a guidance video $G_s$, while palette $\mathcal{P}_s$ provides a color reference image $I_s^{\mathrm{pal}}$.

\vspace{1.5mm}
\noindent \textbf{Coordinate-colored volumes.}
When 3D cuboids are projected into image space, their shapes alone may not reveal an actor's torso orientation or which part of the body is visible in the image.
Inspired by~\cite{bhat2026loosecontrolvideo}, we provide these cues through surface colors defined by normalized local coordinates.
For a surface point in part $k$, let $(\xi,\eta,\zeta)\in[0,1]^3$ denote its normalized local coordinates, increasing from the actor's right to left, bottom to top, and back to front, respectively.
Its coordinate color is then assigned as
\begin{equation}
\widetilde{\mathbf{u}}=(\xi,\bar\eta,\zeta),\qquad
\bar\eta=
\begin{cases}
r\eta, & k=\mathrm{body},\\
r+(1-r)\eta, & k=\mathrm{head},
\end{cases}
\label{eq:coord-color}
\end{equation}
where $r$ is the neck height normalized by the full actor height.
These coordinate colors indicate which part of the body is visible, even when the actor is only partially in frame.

\vspace{1.5mm}
\noindent \textbf{World-fixed grid.}
Actor motion observed in image space does not uniquely determine whether the displacement originates from actor movement or camera movement.
For example, an actor moving left and the camera moving right can both shift the actor's image leftward.
Motivated by visual camera representations~\cite{liu2026omnidirector}, we add a spatial reference with a sphere and a floor grid.
The sphere is centered at the first camera position, with a radius twice the shot's camera-to-actor distance scale.
We draw longitude and latitude lines on the sphere at angular intervals of $2.5^\circ$, $5^\circ$, and $15^\circ$.
We assign grayscale intensities according to line spacing, making coarser lines more prominent than finer ones.
This provides prominent spatial landmarks while retaining finer angular detail.
We also draw a floor grid at the estimated foot level, with each square's side length equal to half the actor height.
These grids serve as spatial anchors whose projections change with camera motion, offering visual cues for distinguishing camera motion from actor motion.

\vspace{1.5mm}
\noindent \textbf{Rendering.}
For each frame $t$, we render the actor volumes and grids using the same camera parameters $(\mathbf K_t,\mathbf R_t,\mathbf t_t)$.
Let $\Omega_t$ denote the set of pixels covered by the projected actor volumes.
For each pixel $\mathbf q\in\Omega_t$, let $z_t(\mathbf q)$ and $\widetilde{\mathbf u}_t(\mathbf q)$ denote the camera-space depth and coordinate color, respectively.
To encode relative depth, we scale the color by
\begin{equation}
a_t(\mathbf q)
=1-\alpha\frac{z_t(\mathbf q)-z_{\min}}{z_{\max}-z_{\min}},
\label{eq:depth-attenuation}
\end{equation}
where $z_{\min}$ and $z_{\max}$ are the minimum and maximum visible volume depths across the shot, and $\alpha$ controls attenuation.

Let $g_t(\mathbf q)$ denote the grayscale intensity of the projected grids at pixel $\mathbf q$ in frame $t$.
Compositing the opaque actor volumes over this background gives
\begin{equation}
G_t(\mathbf q)=
\begin{cases}
a_t(\mathbf q)\,\widetilde{\mathbf u}_t(\mathbf q),
& \mathbf q\in\Omega_t,\\
g_t(\mathbf q)\,\mathbf 1,
& \text{otherwise},
\end{cases}
\label{eq:guidance}
\end{equation}
where $\mathbf 1=(1,1,1)^\top$ repeats the grayscale value across RGB channels.

\vspace{1.5mm}
\noindent \textbf{Palette image.}
We convert the colors $\mathbf c_j$ in $\mathcal P_s$ to RGB and sort them by lightness and hue.
We arrange all eight colors in a single $4\times7$ mosaic, allocating cells according to their proportions $w_j$.
The mosaic is resized to the video resolution to obtain the palette image $I_s^{\mathrm{pal}}$.
This image represents the shot's color distribution without retaining the spatial layout of the source frames.

\subsection{Joint Generation and Condition Routing}
\label{sec:gen}
We build on Wan2.1-VACE~\cite{jiang2025vace}, whose visual conditioning branch injects features into a latent video diffusion transformer.
For shot $s$, the model receives guidance $G_s$, palette $I_s^{\mathrm{pal}}$, background $I_s^b$ and shot description $y_s$.
Reference images for the $J$ target actors, $\{I_i^a\}_{i=0}^{J-1}$, are shared across shots.
Shot descriptions specify actor labels, settings, and actions, while visual conditions provide cues for actor blocking, camera motion, and color.

\vspace{1.5mm}
\noindent \textbf{Latent encoding and noising.}
Let $\mathcal E$ denote the VAE encoder and $V_s^{\mathrm{tgt}}$ a clean target shot.
We encode each target and guidance shot separately, repeating its final frame to reach $4n+1$ frames when needed, so no temporal latent spans a cut.
Omitting padding from the notation, we obtain
\begin{equation}
\mathbf x_{s,0}=\mathcal E(V_s^{\mathrm{tgt}}),
\qquad
\mathbf z_s^G=\mathcal E(G_s).
\label{eq:video-encoding}
\end{equation}
Actor references, background references, and palettes are each encoded as one latent frame,
\begin{equation}
\mathbf z_i^a=\mathcal E(I_i^a),\quad
\mathbf z_s^b=\mathcal E(I_s^b),\quad
\mathbf z_s^{\mathrm{pal}}=\mathcal E(I_s^{\mathrm{pal}}).
\label{eq:image-encoding}
\end{equation}
We concatenate the clean video latents across shots as $\mathbf x_0=[\mathbf x_{1,0},\ldots,\mathbf x_{S,0}]$ and define the noisy latents and target velocity as
\begin{equation}
\mathbf x_\sigma=(1-\sigma)\mathbf x_0
+\sigma\boldsymbol\epsilon,
\qquad
\mathbf v=\boldsymbol\epsilon-\mathbf x_0,
\label{eq:interpolation}
\end{equation}
where $\boldsymbol\epsilon\sim\mathcal N(\mathbf0,\mathbf I)$ and $\sigma\in[0,1]$ is the noise level.

\vspace{1.5mm}
\noindent \textbf{Aligned sequences and conditioning.}
Let $\mathbf Z_0^{\mathrm{ref}}$ collect all actor and background latents, and let
$\mathbf Z_0^{\mathrm{pal}}=[\mathbf z_1^{\mathrm{pal}},\ldots,\mathbf z_S^{\mathrm{pal}}]$.
The main and conditioning branches share the same sequence layout.
The main branch applies Eq.~\ref{eq:interpolation} to video, reference, and palette latents at the same $\sigma$, giving
\begin{equation}
\mathbf X_\sigma=
\bigl[
\mathbf Z_\sigma^{\mathrm{ref}}
\mid \mathbf Z_\sigma^{\mathrm{pal}}
\mid \mathbf x_{1,\sigma},\ldots,\mathbf x_{S,\sigma}
\bigr].
\label{eq:sequence}
\end{equation}
At the corresponding positions, the conditioning branch receives clean reference, palette, and guidance inputs,
\begin{equation}
[\mathbf Z_0^{\mathrm{ref}};\mathbf0;\mathbf M_0],
\quad
[\mathbf Z_0^{\mathrm{pal}};\mathbf0;\mathbf M_0],
\quad
[\mathcal E(\mathbf0);\mathbf z_s^G;\mathbf M_1],
\label{eq:vace-input}
\end{equation}
where $[\cdot;\cdot;\cdot]$ denotes channel concatenation, and $\mathbf M_0$ and $\mathbf M_1$ are all-zero and all-one masks matching their respective inputs.
The zero-valued video in $\mathcal E(\mathbf0)$ has the same length as $G_s$.
Before the first conditioning block, we add the main branch's patch embeddings to the condition tokens.
Each conditioning block then adds its output to the corresponding main block at matching token positions.

\vspace{1.5mm}
\noindent \textbf{Shot conditions.}
Following~\cite{wang2026multishotmaster}, we use shot-dependent temporal RoPE and shot-specific text cross-attention.
For $R$ reference images, temporal indices are $0,\ldots,R-1$ for references and $R+s-1$
for shot $s$'s palette.
The base video indices $\tau_{s,\ell}$ begin after these reserved positions at $R+S$.
For latent frame $\ell$ of shot $s$, we use
\begin{equation}
\widetilde\tau_{s,\ell}
=\tau_{s,\ell}+\frac{s-1}{2},
\qquad s=1,\ldots,S.
\label{eq:shot-rope}
\end{equation}
This preserves relative temporal positions within each shot while adding a shot-dependent phase difference between shots.
Each shot's video tokens cross-attend only to its shot description $y_s$.

\vspace{1.5mm}
\noindent \textbf{Box-routed references.}
We use masked self-attention to associate each actor reference with its assigned box regions.
Let $\mathcal R_i$ denote the video token indices overlapping actor $i$'s expanded projected boxes.
For a video query $j$ and a reference key $j'$ belonging to actor $i$, we define
\begin{equation}
M^{\mathrm{attn}}_{jj'}=
\begin{cases}
0, & j\in\mathcal R_i,\\
-\infty, & j\notin\mathcal R_i.
\end{cases}
\label{eq:mask}
\end{equation}
The same mask allows video queries to access all video tokens across shots and only their own shot's background and palette tokens.
Reference queries access all reference and video tokens, while each palette query accesses only itself.
Both branches apply this mask through
\begin{equation}
\operatorname{Attn}(\mathbf Q,\mathbf K,\mathbf V)=
\operatorname{softmax}\!\left(
\frac{\mathbf Q\mathbf K^\top}{\sqrt d}
+\mathbf M^{\mathrm{attn}}
\right)\mathbf V,
\label{eq:routed-attention}
\end{equation}
where $d$ is the key dimension, and entries of $0$ and $-\infty$ allow and block attention.

The network predicts velocity at video positions using these conditions and routing,
\begin{equation}
\widehat{\mathbf v}=v_\Theta\bigl(\mathbf X_\sigma,\sigma \mid \mathbf Z_0^{\mathrm{ref}},
\mathbf Z_0^{\mathrm{pal}}, \{\mathbf z_s^G, y_s\}_{s=1}^S, \mathbf M^{\mathrm{attn}}\bigr).
\label{eq:velocity-prediction}
\end{equation}

\begin{table*}[t]
\centering
\small
\setlength{\tabcolsep}{2.5pt}
\renewcommand{\arraystretch}{1.12}
\resizebox{\linewidth}{!}{%
\footnotesize
\begin{tabular}{@{}lcccccccccccc@{}}
\toprule
& \multicolumn{3}{c}{Content preservation}
& \multicolumn{5}{c}{Directing fidelity}
& \multicolumn{2}{c}{Instruction following}
& \multicolumn{2}{c}{Color EMD $\downarrow$}\\
\cmidrule(lr){2-4}
\cmidrule(lr){5-9}
\cmidrule(lr){10-11}
\cmidrule(lr){12-13}
Method
& \tworow{Actor}{Binding} $\uparrow$
& \tworow{Cross-shot}{identity} $\uparrow$
& \tworow{Background}{similarity} $\uparrow$
& IoU $\uparrow$
& Orient. $\uparrow$
& \tworow{Rotation}{error} $\downarrow$
& \tworow{Translation}{error} $\downarrow$
& \tworow{Cuts}{accuracy} $\uparrow$
& Action $\uparrow$
& Location $\uparrow$
& +CF
& +VCG\\
\midrule
VACE-Depth
& 21.4\%
& 14.9\%
& 0.466
& \textbf{0.714}
& \underline{87.5\%}
& $6.89^\circ$
& 0.019
& \underline{93.5\%}
& 19.2\%
& 74.6\%
& \textbf{9.83}
& 11.96\\

VACE-Pose
& 26.5\%
& 23.3\%
& 0.502
& \underline{0.705}
& \textbf{87.6\%}
& $5.70^\circ$
& 0.022
& 63.0\%
& 27.9\%
& 76.5\%
& 10.30
& 12.63\\

VACE-Layout
& 31.9\%
& \underline{35.1\%}
& 0.532
& 0.560
& 73.9\%
& $6.26^\circ$
& 0.025
& 31.0\%
& \underline{43.4\%}
& 79.8\%
& \underline{10.05}
& 12.58\\

Wan-Move
& \underline{38.3\%}
& 28.2\%
& \underline{0.628}
& 0.497
& 69.6\%
& $\underline{3.86}^\circ$
& \underline{0.018}
& --
& 24.8\%
& \underline{89.2\%}
& 10.70
& 13.26\\

\midrule
ReScene
& \textbf{59.8\%}
& \textbf{48.0\%}
& \textbf{0.682}
& 0.690
& 87.0\%
& $\mathbf{2.89}^{\circ}$
& \textbf{0.017}
& \textbf{98.5\%}
& \textbf{44.2\%}
& \textbf{92.3\%}
& \multicolumn{2}{c}{10.33}\\
\bottomrule
\end{tabular}%
}
\vspace{-3mm}
\caption{
\textbf{Quantitative comparison.} Only baseline color scores use ColorFM-L (CF) or VideoColorGrading (VCG) postprocessing.}
\vspace{-6mm}
\label{tab:quanti}
\end{table*}

\subsection{Training Strategy}
\label{sec:train}
\vspace{1.5mm}
\noindent \textbf{Self-supervised reconstruction.}
We reconstruct videos from their extracted directing conditions and associated references, requiring no paired recordings of the same direction with different casts and settings.
When constructing references from a clip, we isolate actors using SAM masks~\cite{carion2026sam} and remove people from selected frames with OmniEraser~\cite{wei2025omnieraser}.
We optimize the weighted flow-matching objective~\cite{lipman2022flow},
\begin{equation}
\mathcal L=\mathbb E\!\left[
\frac{w(\sigma)}{N}
\left\|\widehat{\mathbf v}-\mathbf v\right\|_2^2
\right],
\label{eq:training}
\end{equation}
where $w(\sigma)$ is the noise-dependent weight and $N$ is the number of video latent tokens.
The loss is computed only over video positions, excluding reference and palette positions.

\vspace{1.5mm}
\noindent \textbf{Condition augmentation.}
References extracted from a training clip may retain color and spatial cues that overlap with the directing conditions.
To encourage reliance on the palette for output colors, we randomly apply a shared color transformation to all references in a sample, using a LUT or a stronger color perturbation.

To introduce framing variations, we apply the same time-varying crop to target and guidance frames, resize them to the original resolution, and update the camera intrinsics accordingly.
To reduce residual person silhouettes, we replace background references with versions using expanded, coarsely filled removal regions.
We also randomly flip actor references and drop text and palette conditions, while retaining reference images and guidance videos.

\section{Experiments}
\label{sec:exp}
\subsection{Experimental Setup}
\label{sec:setup}

\vspace{1.5mm}
\noindent \textbf{Training data.}
Our training set comprises $2{,}464$ movie scenes containing $5{,}196$ shots, including $969$ scenes from MovieBench~\cite{wu2025moviebench}, $1{,}495$ from Cine250K~\cite{wu2026cinetrans}.
Each scene contains $81$ frames at $16$ fps and $832\times480$ resolution, spanning one to three shots with at least nine frames per shot.
For MovieBench, actor references are obtained from its Character Bank rather than extracted from the clips.
To increase the coverage of camera motion, we additionally use $803$ synthetic scenes from MultiCamVideo~\cite{bai2025recammaster}.
Since the dataset provides ten synchronized views for each scene, we form one to three shots by switching views without temporal gaps.

\vspace{1.5mm}
\noindent \textbf{Implementation Details.}
ReScene is initialized from Wan2.1-VACE-14B~\cite{jiang2025vace}.
We apply rank-$32$ LoRA to the main branch's self-attention layers and fully train those in the conditioning branch.
All other pretrained parameters remain frozen.
We train for $6{,}000$ iterations on four NVIDIA B200 GPUs with a batch size of $4$.
We use AdamW with $\beta_1=0.9$, $\beta_2=0.999$, weight decay $0.01$, and learning rates of $10^{-4}$ for the LoRA and $10^{-5}$ for the others.
Inference uses $25$ steps with CFG~\cite{ho2022classifier} scale $5$ and timestep shift $16$, producing $81$ frames at $832\times480$ resolution and $16$ fps.

\vspace{1.5mm}
\noindent \textbf{Evaluation set.}
We construct $200$ evaluation sets containing $460$ shots from the Condensed Movies dataset~\cite{bain2020condensed}.
Each set uses directing conditions from one scene, while actor and background references come from a scene in another movie which have the same numbers of actors and shots.
Each shot description specifies the target location and actor actions selected from a predefined list of $80$ actions.
Details of scene pairing and caption construction are provided in the supplementary material.

\vspace{1.5mm}
\noindent \textbf{Baselines.}
Since no existing method jointly transfers actor blocking, camera motion, and color palettes from a reference scene to new actors and backgrounds, we construct comparison pipelines by combining existing methods with complementary controls.
We evaluate the released Wan2.1-VACE-14B model~\cite{jiang2025vace} in three conditioning modes using depth maps, pose sequences, and 2D actor layouts extracted from the source scene.
We additionally compare with Wan-Move~\cite{chu2026wan}, an image-to-video model controlled by point trajectories, with a first frame of VACE-Layout for each shot.
We extract trajectories from the source shot using CoTracker3~\cite{karaev2025cotracker3} and align actor trajectories to the generated actors through joint-based scale and position matching.
Finally, we separately apply ColorFM-L~\cite{he2026colorfm} and VCG~\cite{shin2025video} to all baseline outputs for explicit color transfer.

\vspace{1.5mm}
\noindent \textbf{Evaluation metrics.}
We evaluate content preservation, directing fidelity, instruction following, and color matching.
All non-color metrics are computed before color postprocessing.
To assess \emph{content preservation}, we use ArcFace~\cite{deng2019arcface} to evaluate actor binding and cross-shot identity against the assigned actor references.
Background similarity is measured using DINOv2~\cite{oquab2023dinov2}.
\emph{Directing fidelity} is evaluated through actor-box IoU, joint-based torso orientation accuracy, and VGGT-based camera rotation and normalized translation errors~\cite{wang2026vggt}.
Camera errors are measured on shots with moving source cameras and cut accuracy is evaluated using TransNetV2~\cite{soucek2024transnet}. 
We omit this metric for Wan-Move, which generates each shot independently before concatenation.
A video-language model~\cite{bai2025qwen3} assesses \emph{instruction following} by judging whether generated shots satisfy the target captions, with positive judgment rates reported separately for actions and locations.
We quantify \emph{color matching} using earth mover's distance between the generated and target eight-color CIELAB palettes.
Baseline color scores are measured after applying ColorFM-L or VCG separately, while ReScene is evaluated without postprocessing.
Detailed metric definitions and evaluation protocols are provided in the supplementary material.

\begin{figure*}[t]
  \centering
   \includegraphics[width=0.9\linewidth]{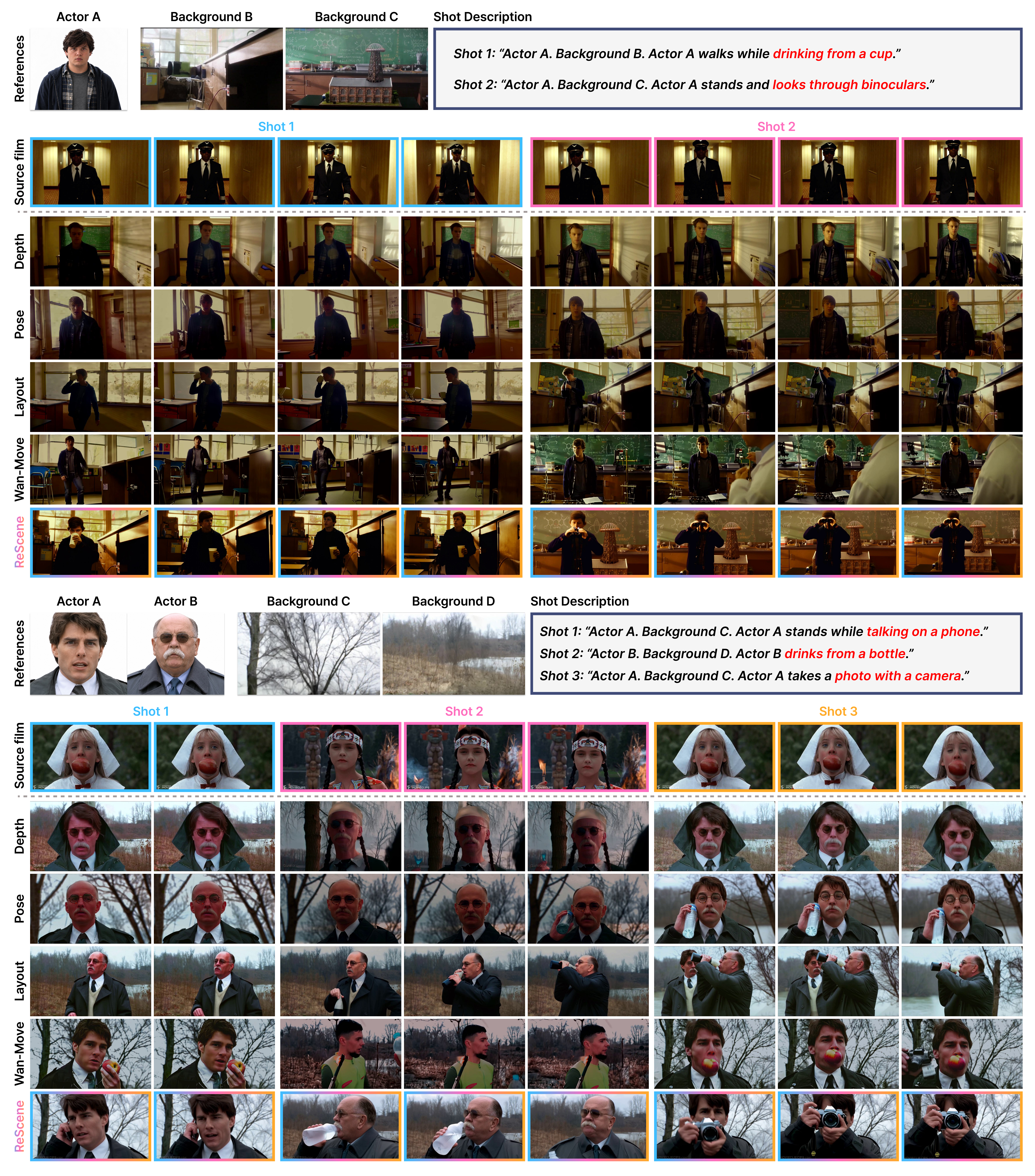}
   \vspace{-3mm}
    \caption{\textbf{Qualitative comparison.} ReScene combines source framing and color with the target actors, backgrounds, and captioned actions.}
    \vspace{-6mm}
   \label{fig:quali}
\end{figure*}

\subsection{Comparison with State-of-the-Art Models}
\label{sec:quant}
\vspace{1.5mm}
\noindent \textbf{Quantitative Comparison}
As shown in \cref{tab:quanti}, ReScene outperforms the baselines in target content preservation and instruction following while achieving competitive directing fidelity.
These results indicate that ReScene can follow the source direction while adapting to the requested actors, backgrounds, and actions.
Depth and pose guidance provide detailed geometric constraints that favor placement and orientation, but may restrict adaptation to new actors, settings, and actions.
VACE-Layout achieves comparable action adherence with less restrictive guidance, but performs worse in actor binding, camera accuracy, and cut timing.
ReScene addresses these requirements through coarse spatial guidance, appearance routing, and joint shot generation.
ColorFM achieves lower palette EMD in some settings by directly adjusting output colors.
Even without post processing, ReScene remains competitive with ColorFM and produces closer palette matches than all baselines with VCG.

\begin{table}[t]
\centering
\small
\setlength{\tabcolsep}{3pt}
\renewcommand{\arraystretch}{1.15}
\resizebox{\linewidth}{!}{%
\begin{tabular}{@{}lccccc@{}}
\toprule
Baseline
& \tworow{Content}{fidelity}
& \tworow{Directing}{fidelity}
& \tworow{Instruction}{following}
& \tworow{Color}{agreement}
& \tworow{Perceptual}{quality} \\
\midrule
VACE-Depth
& \textbf{49.8} / 34.9
& 39.7 / \textbf{45.8}
& \textbf{59.3} / 24.1
& \textbf{41.4} / 30.5
& \textbf{48.5} / 29.5 \\

VACE-Pose
& \textbf{48.1} / 31.9
& \textbf{44.1} / 38.6
& \textbf{58.6} / 24.4
& \textbf{38.0} / 32.9
& \textbf{48.1} / 28.5 \\

VACE-Layout
& \textbf{57.3} / 21.4
& \textbf{55.6} / 23.1
& \textbf{53.9} / 22.0
& \textbf{39.3} / 29.5
& \textbf{45.4} / 30.5 \\

Wan-Move
& \textbf{60.7} / 23.7
& \textbf{59.7} / 25.1
& \textbf{67.5} / 17.6
& \textbf{55.3} / 21.4
& \textbf{72.9} / 10.2 \\
\bottomrule
\end{tabular}
}
\vspace{-3mm}
\caption{
\textbf{User study.}
Values report preference rates (\%) for ReScene / baseline, with ColorFM applied to all baselines. 
}
\vspace{-6mm}
\label{tab:user-study}
\end{table}

\vspace{1.5mm}
\noindent \textbf{User Study}
We conduct a user study on CloudResearch Connect~\cite{hartman2023introducing} with $60$ participants to assess target content fidelity, directing fidelity, instruction following, color agreement, and perceptual quality.
We randomly select $20$ sets from the evaluation set.
Each participant evaluates one pair per case, comparing ReSc\'{e}ne against one of four baselines post-processed with ColorFM, for $20$ comparisons in total.
Baseline assignments and display positions are balanced, with method names hidden and pair order randomized.
As shown in \cref{tab:user-study}, ReScene is preferred in all comparisons except directing fidelity against VACE-Depth.
This exception is consistent with VACE-Depth's dense source guidance, which directly encodes the original scene layout.
These results support the ability of ReScene in transferring directing cues while adapting to new actors, settings, and actions.

\vspace{1.5mm}
\noindent \textbf{Qualitative Comparison.}
We qualitatively compare ReScene with the baselines in \cref{fig:quali}.
All baseline outputs are post processed with ColorFM.
In the classroom example, ReScene captures the source's warm tone and pronounced contrast while retaining the assigned background structures and depicting both cup drinking and binocular use.
Several baselines fail to match the target actor and background references or follow the requested actions.
In the three-shot example, ReScene maintains the intended actor assignments and is the only displayed method to depict the requested camera use in the final shot.
Despite color post processing, the VACE variants exhibit reddish skin tones, while Wan-Move retains the source apple.
These observations are consistent with ReScene’s design, which combines coarse volumes that constrain actor placement without imposing source gestures, masked attention that links each actor reference to its intended region, and palette conditioning during generation. 
Overall, ReScene faithfully incorporates the target actors and backgrounds while preserving the source color palette.

\begin{table}[t]
\centering
\small
\setlength{\tabcolsep}{3pt}
\renewcommand{\arraystretch}{1.12}
\resizebox{\linewidth}{!}{%
\begin{tabular}{@{}lcccc@{}}
\toprule
Variant
& ~~IoU $\uparrow$ ~~
& ~~Orient. $\uparrow$~~
& ~~Rot. err.$\downarrow$~~
& ~~Trans. err.$\downarrow$~~ \\
\midrule
w/o camera grid
& \underline{0.698} & \underline{80.6\%} & $5.55^\circ$ & 0.022 \\

Single cuboid
& 0.672 & 73.8\% & $3.88^\circ$ & 0.022 \\

w/o coordinate colors
& \textbf{0.706} & 73.6\% & $\underline{3.37}^\circ$ & \underline{0.018} \\

\midrule
Full model
& 0.690 & \textbf{87.0\%} & $\mathbf{2.89}^\circ$ & \textbf{0.017} \\
\bottomrule
\end{tabular}
}
\vspace{-2mm}
\caption{
\textbf{Ablation of the directing representation.}
We evaluate actor blocking and camera accuracy.
}
\vspace{-5mm}
\label{tab:ablation}
\end{table}

\subsection{Ablation Study}
\label{sec:ablation}
We compare the full model with variants that use Pl\"ucker-ray conditioning as guidance for camera movement, represent each actor with a single cuboid, or remove coordinate-based surface colors.
\cref{tab:ablation} reports directing fiedlity including actor placement IoU, torso orientation accuracy, and camera rotation and translation errors.
Removing the camera grid increases camera errors while leaving placement IoU nearly unchanged, supporting its role in camera control.
Replacing the separate body and head volumes with a single cuboid reduces both placement IoU and orientation accuracy, suggesting that part-specific geometry provides more effective guidance for actor blocking.
Removing coordinate colors yields the highest placement IoU but lowers orientation accuracy and weakens camera control, supporting their contribution to directional guidance.

\subsection{Editing Cinematic Direction}
\label{sec:editability}
We evaluate actor blocking, camera, and palette edits separately on evaluation sets.
Blocking edits change one actor's position, orientation, or both within one shot.
Camera edits add one of ten motions to the original trajectories of $308$ shots with at least $24$ frames.
Palette edits either perturb CIELAB colors or transfer shot palettes from another scene.
Other input conditions and initial noise remain fixed, with guidance and reference routing updated as needed.
To assess whether changing the conditions produces the intended edits, we compare outputs before and after editing against the same edited targets.
We use placement IoU and torso orientation accuracy for blocking edits, camera rotation and translation errors for camera edits, and palette EMD for color edits.
We additionally measure actor binding and background similarity on the edited outputs against the target references to assess whether the requested actors and backgrounds are retained.
Furthermore, we conduct human evaluation on whether the requested changes are perceptually clear and whether unrelated content remains consistent with the videos before editing.
$20$ participants assess $10$ randomly selected examples per edit type.
They view the requested edit along with the videos before and after editing and rate edit adherence and content preservation on a five-point scale.

\begin{figure}[t]
  \centering
   \includegraphics[width=\linewidth]{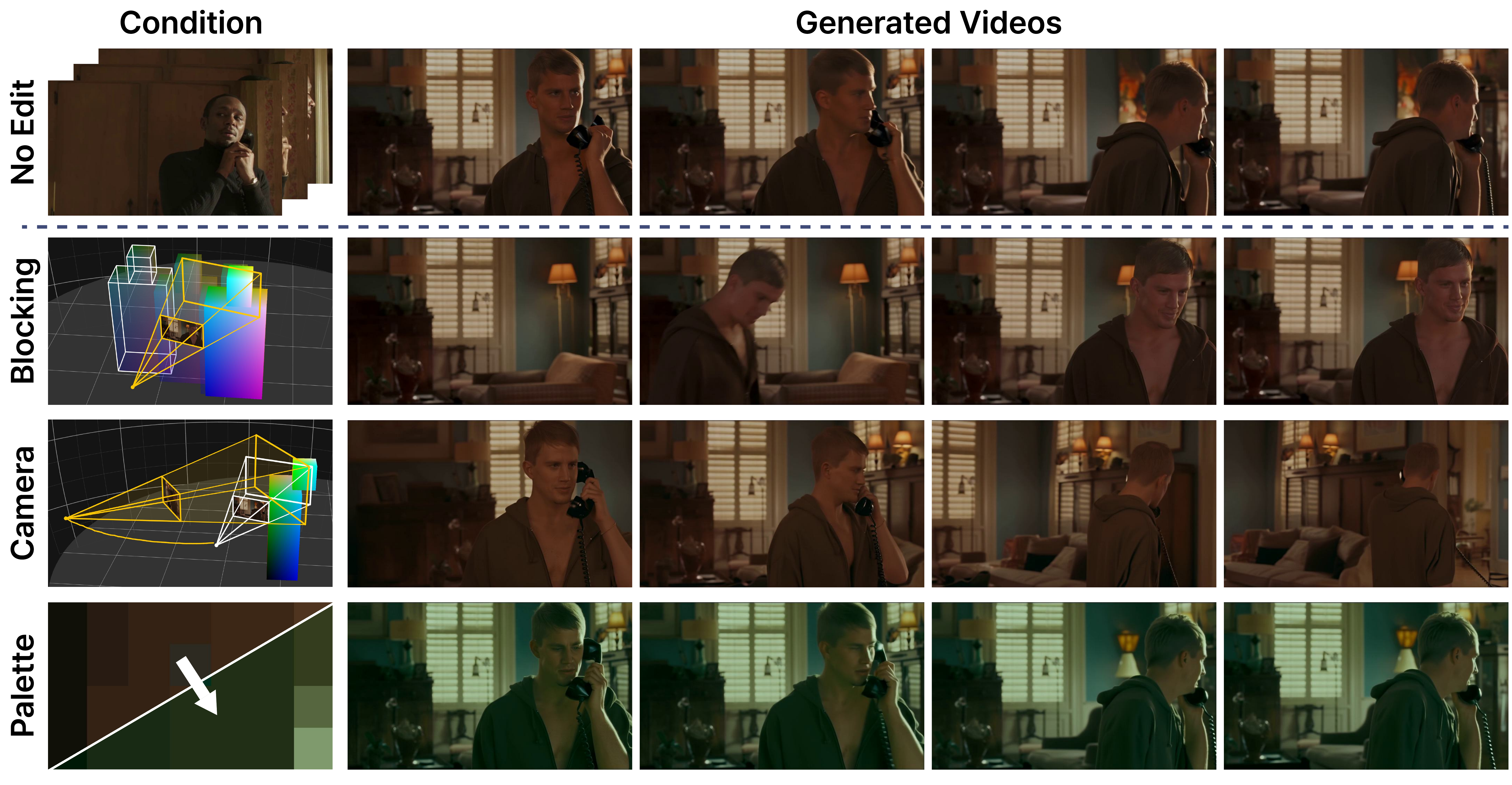}
   \vspace{-7mm}
    \caption{\textbf{Editing cinematic direction.} Actor blocking, camera motion, and palette are edited separately while other input conditions remain fixed. The top row shows the unedited result.}
    \vspace{-2mm}
   \label{fig:editing}
\end{figure}

\cref{tab:editing} shows that blocking edits improve placement and orientation accuracy, while camera edits reduce rotation and translation errors and palette edits improve color matching relative to the outputs before editing.
These improvements demonstrate that modifying the extracted representation produces corresponding changes in the generated videos.
Human ratings further support the effectiveness of the requested edits and the preservation of the remaining scene content.
The examples in \cref{fig:editing} illustrate selective changes while largely retaining actor identity, background content.

\begin{table}[t]
\centering
\small
\setlength{\tabcolsep}{3pt}
\renewcommand{\arraystretch}{1.12}
\resizebox{\linewidth}{!}{%
\begin{tabular}{@{}llcccccc@{}}
\toprule
Editing
& Metric
& Before
& After
& \tworow{Actor}{Bind.}
& \tworow{BG}{Sim.}
& \tworow{Edit}{adher.} $\uparrow$
& \tworow{Cont.}{prese.} $\uparrow$ \\
\midrule
\multirow{2}{*}{Blocking}
& IoU $\uparrow$
& 0.482 &0.649 & \multirow{2}{*}{53.1\%} 
&\multirow{2}{*}{0.681} & \multirow{2}{*}{4.41} & \multirow{2}{*}{3.99}\\
& Orient. $\uparrow$
& 52.7\% &71.6\% & & & & \\
\midrule
\multirow{2}{*}{Camera}
& Rot. Err $\downarrow$
& $6.31^\circ$ & $2.98^\circ$  
& \multirow{2}{*}{59.3\%}
& \multirow{2}{*}{0.657} & \multirow{2}{*}{4.04} & \multirow{2}{*}{3.94}\\
& Trans. Err $\downarrow$
& 0.122&0.071 & & \\
\midrule
Palette
& EMD $\downarrow$
& 16.70 &11.02 & 60.0\% & 0.683 & 4.37  & 3.98\\
\bottomrule
\end{tabular}%
}
\vspace{-2mm}
\caption{
\textbf{Editing evaluation.}
Unedited and edited outputs are evaluated against the same edited targets.
The last two columns report mean five-point ratings of edit adherence and content preservation.}
\vspace{-5mm}
\label{tab:editing}
\end{table}

\section{Conclusion}
We presented ReScene for transferring cinematic direction from a multi-shot reference video to new actors and settings.
Our method extracts actor blocking, camera motion and color palettes into an explicit directing representation.
Coordinate-colored actor volumes and world-fixed grids provide visual guidance, while spatial reference routing associates target actors with their intended regions during joint generation.
Automatic and human evaluations show improved target content fidelity and instruction following over most baselines along with competitive color agreement.
The representation also supports separate edits to actor blocking, camera motion, and color while retaining the target appearance references.

\noindent \textbf{Limitations and Future Work.}
Although ReScene enables cinematic transfer across multiple shots, extracting directing representation relies on multiple external models and is sensitive to their estimation errors.
We will explore a unified extraction pipeline that jointly estimates and refines actor geometry and camera motion to reduce these dependencies.
\newpage
{
    \small
    \bibliographystyle{ieeenat_fullname}
    \bibliography{main}
}

\clearpage
\maketitlesupplementary
\appendix
\setcounter{section}{0}
\numberwithin{equation}{section}
\setcounter{equation}{0}
\setcounter{table}{0}
\renewcommand{\thetable}{S\arabic{table}}
\setcounter{figure}{0}
\renewcommand{\thefigure}{S\arabic{figure}}

This supplement describes how ReScene extracts scene geometry and renders the visual inputs that guide video generation. 
We then explain how we construct evaluations and shot captions, compare ReScene with the baselines, and evaluate edits to actor blocking, camera motion and color.

\section{Representation Extraction}

\noindent \textbf{Shot geometry.}
We use a first camera frame of each shot as its world coordinate system, with the vertical axis pointing down.
SAM~3.1~\cite{carion2026sam} supplies person masks and tracks, VGGT-$\Omega$~\cite{wang2026vggt} estimates camera intrinsics, poses and scene depth, and SAM~3D~Body~\cite{yang2026sam} estimates body meshes at four-frame intervals.
For a body keypoint at image position $q$ with estimated body depth $\hat z$, the scale observation is $D_t(q)/\hat z$, where $D_t$ is the scene depth at frame $t$. We aggregate valid observations inside the actor mask by their median to obtain a track scale, then transform the aligned geometry into the shot frame using the estimated pose.

\paragraph{Actor volumes.}
We estimate extents from frames in which the actor mask covers at least $1\%$ of the image and clears its boundary. The full-body volume follows the mid-hip horizontally and extends from the feet to the top of the head with a $3\%$ height margin. For height $H$, its width and depth are $0.42H$ and $0.26H$.
We stabilize height within posture segments so a sustained change, such as sitting down, can change the estimated extent. We smooth the center with a three-record median and the horizontal torso heading with a three-record circular mean.
We divide the volume at the neck. The body keeps the full width and depth, while head vertices determine the narrower head extent and its horizontal offset. Both parts share the torso yaw. When yaw is unknown, we use a camera-facing fallback and set the two horizontal coordinate-color channels to $0.5$.

\paragraph{Matching tracks across shots.}
We compare tracks from different shots and tracks that occur at disjoint times within a shot.
We sample crops across a track's visible duration and rank them by size, sharpness and overlap with other tracks. ArcFace~\cite{deng2019arcface} provides face similarity, and Qwen3-VL-8B~\cite{bai2025qwen3} compares three crops and a context frame per track.
With faces available on both sides, we link a pair if its cosine similarity is at least $0.60$ and the verifier returns \emph{yes} or \emph{unsure}, or if similarity is at least $0.35$ and the verifier returns \emph{yes} with confidence at least $0.70$.
When a face is unavailable on one side, a link requires a \emph{yes} with confidence at least $0.90$.
We merge links in descending confidence order and keep tracks that are visible simultaneously in groups.

\paragraph{Visual conditions.}
We render coordinate-colored head and body volumes against a sphere grid centered at the first camera position and a floor grid anchored at the estimated sole level.
For the palette, we sample eight frames evenly from the first to the last frame. We discard the top $3\%$ and bottom $12\%$ of rows and residual black bars, resize to $104\times60$, and convert the pixels to CIELAB (D65). We initialize eight clusters at pixels nearest evenly spaced lightness quantiles from $2\%$ to $98\%$ and run 20 Lloyd iterations. The cluster centers give the colors and their pixel fractions give the weights in the $4\times7$ palette mosaic.
We reuse one appearance reference per actor across shots. When constructing references from footage, we select a sharp, minimally occluded crop, isolate the actor with its mask, and place it on a white canvas. For each background we start with the first frame unless another is clearer or has less person coverage. We apply morphological closing to the combined person mask, dilate it by 12 pixels, and inpaint with OmniEraser~\cite{wei2025omnieraser}. We retain the original pixels outside the feathered mask.
Video tokens within an actor's expanded projected region can attend to that actor's reference. We recompute these regions after a camera or blocking edit.

\section{Evaluation Cases and Shot Captions}

The transfer evaluation comprises 200 cases and 460 shots from Condensed Movies~\cite{bain2020condensed}.
Each case pairs two scenes from different films with matching numbers of main actors and shots.
The source supplies the actor blocking, camera trajectory, palette and duration of each shot.
The donor supplies one appearance reference per actor and one background reference per shot. We match actor slots by label and backgrounds by shot order.
Before generation, a vision-language model compares the donor background images with descriptions of the source framing and actions to check their compatibility.

\paragraph{Source caption and location transfer.}
Qwen3-VL-8B~\cite{bai2025qwen3} describes up to six frames of a source shot with the main actors marked by boxes. The caption lists the actor labels, a \texttt{Now:} location field, and one action phrase per named actor. The same label identifies the same actor across shots. When another person is partly visible, the caption ends with ``Another person is partly visible.'' We filter out descriptions of screen position, camera-relative facing, framing, camera movement, lighting, color and actor appearance.
We then edit this caption in two deterministic text-processing steps. First, for shot $k$, we substitute the location from shot $k$ of the donor scene, which also supplies the target background image. We keep the source actor labels and action phrases at this step and reapply the caption filter.

\paragraph{Action selection.}
Second, we replace eligible actor phrases using the three lists in Table~\ref{tab:resc-supp-actions}. We classify a shot as tight when its largest head spans at least $35\%$ of the frame height. Eligible actors in tight shots draw from the face list. In wider shots, the source orientation class determines whether an actor draws from the rear-view list or the arms-and-props list.
A hash of the case, shot and actor identifiers selects the entry. We skip primary actions already assigned in the case and restrict the eligible entries for walking or lying actors to actions compatible with that posture. If the caption filter changes the edited text, we try the next entry. For example, the filter can interpret ``puts on glasses'' as an appearance description in some sentence forms.

We retain the source phrase for a rear-facing actor in a tight shot, for ``is present'', for contact or position relative to another person, and for a posture change during the shot. 
We keep this exception because our pilot study indicates that replacing such phrases can change the staging. 

\paragraph{Sentence construction.}
We preserve the original posture (standing, sitting, walking, lying or kneeling) when one is specified. The hash selects the sentence form as well. The four forms are illustrated by (i) ``stands and sings'', (ii) ``stands while whistling'', (iii) ``sits, drinks from a cup, then looks up'', and (iv) ``sneezes while lying down''.
In form~(iii), the follow-up is one of \emph{smiles}, \emph{nods}, \emph{looks down}, \emph{looks up}, \emph{sighs}, \emph{closes the eyes}, \emph{raises the eyebrows} and \emph{laughs}. When the original phrase gives no posture, we use the primary action alone and retain the follow-up in form~(iii).
ReScene and Wan-Move receive one action caption per shot. For VACE, we concatenate the shot captions in order and expand the actor labels in the actor list with hair and clothing descriptions from their reference images.

\begin{table*}[t]
  \centering
  \small
  \begin{tabular*}{\textwidth}{@{\extracolsep{\fill}}p{.23\textwidth}p{.23\textwidth}p{.23\textwidth}p{.23\textwidth}@{}}
    \hline
    \multicolumn{4}{@{}l}{\textbf{Face (40 entries)}} \\
    \raggedright laughs & \raggedright yawns & \raggedright smiles broadly & \raggedright frowns \tabularnewline
    \raggedright cries & \raggedright winks & \raggedright sneezes & \raggedright whistles \tabularnewline
    \raggedright gasps in surprise & \raggedright sings & \raggedright covers the mouth with one hand & \raggedright rubs the eyes with one hand \tabularnewline
    \raggedright scratches the head & \raggedright strokes the chin & \raggedright runs a hand through the hair & \raggedright puts a finger to the lips \tabularnewline
    \raggedright wipes the forehead with one hand & \raggedright rests the chin on one hand & \raggedright covers the face with both hands & \raggedright pinches the bridge of the nose \tabularnewline
    \raggedright tucks hair behind the ear & \raggedright fans the face with one hand & \raggedright blows the nose with a tissue & \raggedright bites a fingernail \tabularnewline
    \raggedright salutes & \raggedright drinks from a cup & \raggedright drinks from a bottle & \raggedright talks on a phone \tabularnewline
    \raggedright eats an apple & \raggedright eats a sandwich & \raggedright puts on sunglasses & \raggedright puts on a hat \tabularnewline
    \raggedright puts on glasses & \raggedright reads a book & \raggedright looks through binoculars & \raggedright takes a photo with a camera \tabularnewline
    \raggedright puts on headphones & \raggedright applies lipstick & \raggedright smells a flower & \raggedright chews on a pen \tabularnewline
    \noalign{\smallskip}
    \multicolumn{4}{@{}l}{\textbf{Arms and props (30 entries)}} \\
    \raggedright waves one hand & \raggedright raises both hands & \raggedright crosses arms & \raggedright claps hands \tabularnewline
    \raggedright points with one hand & \raggedright puts hands on hips & \raggedright shrugs & \raggedright stretches both arms \tabularnewline
    \raggedright salutes & \raggedright gives a thumbs-up & \raggedright checks a wristwatch & \raggedright opens an umbrella \tabularnewline
    \raggedright reads a newspaper & \raggedright takes a selfie with a phone & \raggedright puts on a jacket & \raggedright bows \tabularnewline
    \raggedright drinks from a cup & \raggedright drinks from a bottle & \raggedright talks on a phone & \raggedright types on a phone \tabularnewline
    \raggedright eats an apple & \raggedright reads a book & \raggedright writes in a notebook & \raggedright takes a photo with a camera \tabularnewline
    \raggedright puts on a hat & \raggedright scratches the head & \raggedright covers the face with both hands & \raggedright fans the face with one hand \tabularnewline
    \raggedright tosses a ball and catches it & \raggedright wraps a scarf around the neck &  &  \tabularnewline
    \noalign{\smallskip}
    \multicolumn{4}{@{}l}{\textbf{From behind (10 entries)}} \\
    \raggedright waves one hand & \raggedright raises both hands & \raggedright puts hands on hips & \raggedright talks on a phone \tabularnewline
    \raggedright scratches the back of the head & \raggedright stretches both arms & \raggedright puts on a hat & \raggedright opens an umbrella \tabularnewline
    \raggedright clasps hands behind the back & \raggedright puts on a jacket &  &  \tabularnewline
    \hline
  \end{tabular*}
  \caption{Primary actions for constructing evaluation captions, grouped by the actor's visibility in the source shot. The three lists contain 80 entries. Actions that suit multiple views appear in each applicable list.}
  \label{tab:resc-supp-actions}
\end{table*}

\section{Baseline Conditions and Automatic Evaluation}

\begin{table}[t]
  \centering
  \small
  \begin{tabular}{@{}ll@{}}
    \hline
    Method & Source directing input \\
    \hline
    VACE-Depth  & Per-frame depth maps \\
    VACE-Pose   & Per-frame pose sequences \\
    VACE-Layout & Per-frame 2D actor layouts \\
    Wan-Move    & Point trajectories per shot \\
    \hline
  \end{tabular}
  \caption{Directing conditions for the four comparison pipelines.}
  \label{tab:resc-supp-baselines}
\end{table}

The three VACE variants use Wan2.1-VACE-14B~\cite{jiang2025vace} with the controls in Table~\ref{tab:resc-supp-baselines}.
For Wan-Move~\cite{chu2026wan}, VACE-Layout generates the first frame of each shot. We align CoTracker3~\cite{karaev2025cotracker3} source actor trajectories to the generated actors using their joints.
For Table~1 of the main paper, we measure all non-color metrics before postprocessing. For baseline color scores, we apply ColorFM-L~\cite{he2026colorfm} and VideoColorGrading~\cite{shin2025video} separately. We score ReScene as generated.

\paragraph{Placement and facing direction.}
Box intersection-over-union (IoU) measures localization in object detection~\cite{rezatofighi2019generalized}. We use it to measure whether a generated person occupies the requested part of the frame.
For target box $b$ and generated box $\hat b$, the score is $|b\cap\hat b|/|b\cup\hat b|$. In each evaluated frame we choose the one-to-one assignment that maximizes the sum of IoUs. An unmatched target receives zero.
Human orientation benchmarks estimate the direction a body faces relative to the camera~\cite{wu2020mebow}. In our evaluation, we classify the generated torso from its joints and the target torso from its yaw into four $90^\circ$ sectors (front, left, right and back). Orientation accuracy is the percentage of evaluated comparisons in which the two classes agree.

\paragraph{Actor identity and background.}
ArcFace learns face embeddings for identification and verification~\cite{deng2019arcface}. We use these embeddings to test whether the actor in a given slot resembles its assigned reference. Let $s_{ij}$ be the cosine similarity between the generated face in slot $i$ and reference $j$ for the same case. Binding succeeds when $i=\arg\max_j s_{ij}$ and $s_{ii}>\tau_{\mathrm{id}}$, the calibrated evaluation threshold. For cross-shot identity we compare an actor recurring in multiple shots with the same assigned reference across those shots.
DINOv2 provides visual descriptors used for instance retrieval~\cite{oquab2023dinov2}. For background similarity we extract features from the generated background and the donor background for the corresponding shot. We convert both to grayscale so that a change in the requested palette has less influence on this comparison.

\paragraph{Camera trajectories.}
Camera-controlled video methods such as CameraCtrl~\cite{he2024cameractrl} report rotation and translation errors separately to assess adherence to a requested camera path. We estimate poses with VGGT, express each trajectory relative to its own first frame, and evaluate Table~1 on shots with moving source cameras.
Let $R_t$ and $\hat R_t$ be the target and generated first-frame-relative rotations. With $u_t=(\operatorname{tr}(\hat R_t^\top R_t)-1)/2$, the mean angular error over evaluated frames $\mathcal T$ is
\[
e_R=\frac{180}{\pi|\mathcal T|}\sum_{t\in\mathcal T}
 \arccos\!\bigl(\min(1,\max(-1,u_t))\bigr).
\]
For translation we compare the normalized camera-center trajectories in their first-frame coordinate systems. Rotation is reported in degrees and translation in normalized scene units.

\paragraph{Cut timing and instruction following.}
TransNetV2 detects shot transitions in video~\cite{soucek2024transnet}. We compare its predicted boundaries with the source cut sequence. A case is correct when every requested boundary has a detection within two frames and there are no extra detections. Cut accuracy is the percentage of correct cases. Wan-Move receives its cut times when its independently generated shots are concatenated, so we omit its cut score.
T2V-CompBench uses multimodal judgments to evaluate whether generated videos bind actions to the requested subjects~\cite{sun2025t2v}. We use Qwen3-VL~\cite{bai2025qwen3} to judge the captioned actor actions and the requested location for each shot. For each category, the reported rate is the number of positive judgments divided by the number of evaluated judgments in that category.

\paragraph{Palette distance.}
In image retrieval, earth mover’s distance~(EMD) measures the dissimilarity between weighted color distributions~\cite{rubner2000earth}. 
For each generated shot we extract an eight-color palette using the same procedure as for its target. 
Let $(\hat c_i,\hat w_i)$ and $(c_j,w_j)$ denote generated and target CIELAB centers and their pixel fractions. 
We compute
\[
\begin{aligned}
\operatorname{EMD}&=\min_{\gamma\geq0}\sum_{i,j}\gamma_{ij}
       \|\hat c_i-c_j\|_2,\\
\text{subject to }&\quad\sum_j\gamma_{ij}=\hat w_i,\quad
                         \sum_i\gamma_{ij}=w_j .
\end{aligned}
\]
Each $\gamma_{ij}$ moves a fraction of the generated color mass to a target color at cost $\Delta E_{76}$. A lower score indicates closer agreement in both colors and proportions.

\paragraph{Pairwise preference study.}
For each criterion, we exclude ``Cannot judge'' responses before computing preference rates. 
The denominator includes responses favoring ReScene, responses favoring the baseline, and responses rating the two videos as similar.
~\cref{tab:user-study} reports only the percentages favoring ReScene and the baseline.

\section{Selective Editing and Evaluation}

For each edit, we generate a pair using the same initial noise, actor and background references, shot descriptions and shot lengths. We change one directing condition and retain the other two.

\paragraph{Blocking.}
We edit one actor in one shot by changing its position, its torso yaw or both.
A turn changes the yaw of the head and body together. A position edit shifts the actor horizontally and may also change its distance from the camera.
We check the projected visibility of the edited actor and the other actors, then render the updated guidance and recompute actor-reference routing.

\paragraph{Camera.}
We apply one of ten motions to the original trajectory in each of the 308 shots with at least 24 frames.
The added motion increases linearly from zero at the first frame to the sampled amplitude at the last frame (Table~\ref{tab:resc-supp-motion}).
We reproject the actor volumes and grids through the edited cameras. The sphere center, radius, floor level and grid anchors retain their original values.

\begin{table}[t]
  \centering
  \small
  \begin{tabular}{@{}ll@{}}
    \hline
    Added motion & Final amplitude \\
    \hline
    Pan left or right      & $[5^\circ,15^\circ]$ \\
    Tilt up / down         & $[3^\circ,8^\circ]$ / $[2^\circ,5^\circ]$ \\
    Dolly in / out         & $[0.1,0.3]\,d_0$ / $[0.3,1.0]\,d_0$ \\
    Vertical arc up / down & $[10^\circ,30^\circ]$ / $[8^\circ,20^\circ]$ \\
    Arc left or right      & $[15^\circ,45^\circ]$ \\
    \hline
  \end{tabular}
  \caption{Camera edit amplitudes. $d_0$ is the distance from the first camera center to the pivot actor's reference point. Dolly motions keep the focal length fixed.}
  \label{tab:resc-supp-motion}
\end{table}

\paragraph{Palette.}
We either perturb a case's palette colors with a shared chromatic offset and lightness multiplier, retaining its cluster weights, or borrow the shot palettes and weights from another film in shot order.
For direct perturbations, we score against the target colors after conversion to the 8-bit sRGB palette image and back to CIELAB.

\paragraph{Reading Table~4 of the main paper.}
Both \emph{Before} and \emph{After} compare the generated output with the same edited target.
For blocking, the metrics are placement IoU and torso orientation accuracy. For camera motion, they are rotation and translation errors on the edited shots. For palette edits, we measure color EMD against the requested shot palettes.
Actor binding and background similarity compare the edited output to its assigned appearance references. Participants compare the videos before and after each edit to judge how much of the remaining content is preserved.

\end{document}